\documentclass[10pt]{article}
\usepackage[preprint]{tmlr}
\usepackage[T1]{fontenc}
\usepackage[utf8]{inputenc}
\usepackage{lmodern}
\usepackage{graphicx}
\usepackage{amsmath,amssymb,amsthm}
\usepackage{booktabs}
\usepackage{xcolor}
\usepackage{hyperref}
\hypersetup{colorlinks=true,linkcolor=blue!50!black,citecolor=blue!50!black,urlcolor=blue!50!black}
\usepackage{url}
\usepackage{tikz}
\usetikzlibrary{arrows.meta,decorations.pathreplacing,positioning}
\usepackage{caption}
\newtheorem{theorem}{Theorem}
\newtheorem{lemma}{Lemma}
\newtheorem{proposition}{Proposition}
\newtheorem{corollary}{Corollary}

\title{How Many Labels Does Concept Erasure Need? A Lower Bound for Prior-Free Erasers and the Price of a Dictionary Prior}
\author{\name Arsalan Kaleem \email arsalanabbasi.here@gmail.com\\
\addr The Shaikh Ayaz University, Shikarpur, Sindh, Pakistan}

\newsavebox{\fitbox}
\newcommand{\fitwidth}[1]{\sbox{\fitbox}{#1}\ifdim\wd\fitbox>\linewidth\resizebox{\linewidth}{!}{\usebox{\fitbox}}\else\usebox{\fitbox}\fi}
\begin{document}
\maketitle

\begin{abstract}
Linear concept erasure removes the linearly decodable part of an attribute from a model's
representations, and leakage, the accuracy of a fresh probe on the edited data, says
whether it worked. We study how leakage depends on the number $n$ of labelled examples
used to fit the eraser. Fitting the eraser on the probe's own data gives leakage below
chance (0.33 to 0.40 in five settings), an artefact we explain. On held-out data, a
rank-one eraser such as LEACE leaves an expected fraction $r_1(n)$ of the attribute's
separation, close to $1/(1 + nD^2/4d)$, where $d$ is the dimension and $D^2$ the separation
before editing. The law predicts LEACE's residual with mean absolute error 0.018 in our
five main settings and 0.008 in 18 further ones, which include Gemma-2-2B. We prove that,
for Gaussian classes, every eraser fitted on the labelled sample alone that removes $k$
dimensions leaves at least $r_1(n)(d-k)/(d-1)$ of the separation for some attribute
direction, and for every direction if it is affine-equivariant; with known covariance this
is the minimax risk. Unlabelled data can beat the bound, but not for every attribute. With
50 labels, the span of 200 sparse autoencoder atoms beats it for gender in every
repetition on Pythia-70M and Gemma-2-2B, and never for profession. Classical dictionaries
do as well on two of three datasets, and random directions drawn from the high-variance
subspace often leave less of the attribute, usually at a higher cost to the task. Inside
the model the atom span adds 1.0 to 3.9 nats per token to next-token loss, against at most
0.17 for LEACE. All guarantees concern linear probes: after LEACE an MLP can
still recover the attribute almost fully. We end with a reporting protocol for erasure claims.

Code and results: \url{https://github.com/ArsalanKaleem/debiasability-curve}.
\end{abstract}


\section{Introduction}\label{sec:intro}

Concept erasure removes information about an attribute, such as gender, from a model's
representations so that a downstream classifier cannot use it. Linear erasers remove the
linearly decodable part of that information in closed form; throughout, ``erasure'' means
this, and Appendix~\ref{app:mlp} shows that it is not removal against nonlinear probes. Iterative nullspace projection (INLP) removes directions found by successive
probes \citep{ravfogel2020inlp}, and LEACE removes the attribute's cross-covariance with
the smallest possible change \citep{belrose2023leace}. Whether an edit worked is judged by
\emph{leakage}: the accuracy of a fresh probe trained to recover the attribute from the
edited representations.

LEACE's guarantee is exact on the data the eraser is fitted on. In practice the eraser is
fitted on a few hundred or a few thousand labelled examples and applied to everything
else. This paper asks how leakage on new data depends on the number $n$ of labelled
examples, and what can be done when $n$ is small. Our contributions are as follows.

\begin{enumerate}
\item \emph{A common protocol reports an artefact.} Fitting the eraser on the same pool
  the leakage probe is trained and tested on gives leakage below chance, 0.33 to 0.40 in
  five settings. We show why: the eraser forces the two halves of the pool to carry equal
  and opposite residual signals (Section~\ref{sec:illusion}).
\item \emph{Held-out leakage follows a label-count law.} A rank-one eraser fitted on $n$
  examples leaves an expected fraction $r_1(n)$ of the attribute's separation, which we
  give as a one-dimensional integral and approximate by $1/(1 + nD^2/4d)$, where $d$ is
  the dimension and $D^2$ the separation before editing. For a binary attribute every
  LEACE variant leaves exactly this residual, whatever covariance estimate it uses. The
  law predicts LEACE's residual with mean absolute error 0.018 in five model and dataset
  settings (Section~\ref{sec:law}) and 0.008 in 18 further settings on three models
  (Section~\ref{sec:large}).
\item \emph{Removing more dimensions does not fix it, without a prior.} We prove that, for
  Gaussian classes, every eraser fitted on the labelled sample alone that removes $k$ of
  $d$ dimensions leaves at least $r_1(n)(d-k)/(d-1)$ of the separation in the worst case
  over attribute directions, and for every direction if it is affine-equivariant. With known covariance the
  bound is attained, so it is the minimax risk. On Pythia-70M with Bias in Bios and 50
  labels, reaching a residual of 0.1 this way requires removing at least 418 of 512
  dimensions (Section~\ref{sec:bound}).
\item \emph{A prior beats the bound for some attributes, at a price.} A method can do better than the bound
  only for attribute directions its built-in preferences favour. Projecting out the span of 200 sparse
  autoencoder (SAE) decoder atoms ranked with 50 labels leaves 0.09 of the separation,
  where the bound allows no better than 0.32. LEACE needs 106 to 739 labels to match its
  leakage, depending on the setting. The prior is not specific to SAEs: fitted on the same
  unlabelled tokens, classical dictionary learning and $k$-means match or beat the SAE on
  two of three datasets. With public SAEs on three further pairs of occupations, the atom span
  beats the bound for gender in all 30 repetitions and for profession in none, on both
  Pythia-70M and Gemma-2-2B. The price is paid inside the model: the projection adds 1.0
  to 3.9 nats per token to next-token loss, against at most 0.17 for LEACE
  (Sections~\ref{sec:prior}, \ref{sec:large} and~\ref{sec:cost}).
\end{enumerate}

\begin{figure*}[t]
\centering
\resizebox{\linewidth}{!}{%
\begin{tikzpicture}[font=\sffamily\footnotesize, >=Latex,
  seg/.style={draw, minimum height=6mm, inner sep=1pt, align=center},
  lab/.style={font=\sffamily\scriptsize, align=center}]
  \node[font=\sffamily\small\bfseries, anchor=west] at (-0.2,2.7) {(a) Where the edit is fitted};
  \node[lab, anchor=east] at (1.15,1.85) {held-out};
  \node[seg, fill=orange!20, minimum width=26mm] (f1) at (2.55,1.85) {fit edit ($n$ labels)};
  \node[seg, fill=blue!12, minimum width=18mm, right=0pt of f1] (a1) {probe train};
  \node[seg, fill=blue!25, minimum width=18mm, right=0pt of a1] (b1) {probe test};
  \node[lab, anchor=east] at (1.15,0.85) {in-sample};
  \node[seg, fill=black!5, minimum width=26mm] (f2) at (2.55,0.85) {unused};
  \node[seg, fill=blue!12, minimum width=18mm, right=0pt of f2] (a2) {probe train};
  \node[seg, fill=blue!25, minimum width=18mm, right=0pt of a2] (b2) {probe test};
  \draw[decorate, decoration={brace, amplitude=4pt, mirror}, thick] ([yshift=-1mm]a2.south west) -- ([yshift=-1mm]b2.south east)
     node[midway, below=4pt, lab] {edit fitted here:\\leakage reads below chance};
  \begin{scope}[shift={(10.6,0.6)}]
    \node[font=\sffamily\small\bfseries, anchor=west] at (-1.3,2.3) {(b) No prior};
    \fill[blue!8] (0,0) -- (35:2.0) arc (35:85:2.0) -- cycle;
    \draw[->, very thick, black] (0,0) -- (60:1.9) node[above right=-1pt, lab] {true $\delta$};
    \draw[->, thick, blue!70!black] (0,0) -- (45:1.9) node[right, lab] {estimate $\hat u$};
    \node[lab, text width=34mm, anchor=north] at (0.4,-0.15) {with $n$ labels $\hat u$ misses $\delta$ by a random angle; extra removed dimensions are spread over all $d-1$ others};
  \end{scope}
  \begin{scope}[shift={(15.4,0.6)}]
    \node[font=\sffamily\small\bfseries, anchor=west] at (-1.3,2.3) {(c) Subspace prior};
    \fill[orange!25] (-0.25,-0.05) -- (1.05,1.95) -- (1.55,1.95) -- (0.25,-0.05) -- cycle;
    \draw[->, very thick, black] (0,0) -- (60:1.75) node[left=2pt, lab] {true $\delta$};
    \node[lab, orange!60!black] at (1.75,1.25) {span of\\$k$ atoms};
    \node[lab, text width=34mm, anchor=north] at (0.4,-0.15) {a dictionary from unlabelled data supplies a subspace that already contains $\delta$; labels only rank its atoms};
  \end{scope}
\end{tikzpicture}}
\caption{(a) The held-out protocol fits the eraser on $n$ labelled examples that the
leakage probe never sees; the in-sample protocol fits it on the probe's own data.
(b) Without prior knowledge the estimated direction misses the attribute direction, and
removing more dimensions helps only in proportion to $k/(d-1)$ (Theorem~\ref{thm:bound}).
(c) A subspace prior removes the attribute at small $n$ because the subspace is fixed
before any label is seen}
\label{fig:overview}
\end{figure*}
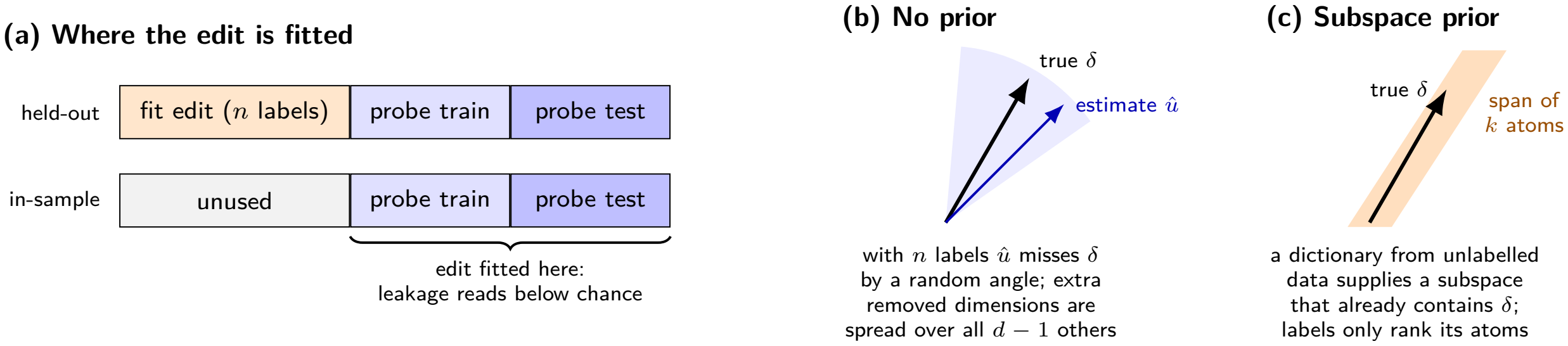

We also find that the debiasing outcome on Bias in Bios arrives before erasure does, while
on CivilComments it does not (Section~\ref{sec:ood}). The practical message fits in a
short protocol (Section~\ref{sec:discussion}): report leakage on data the edit never saw,
report $n$, compare against the label-count law, and report the cost to the model next to
the leakage. Figure~\ref{fig:overview} summarises the protocol and the geometry behind the
bound.

\section{Related work}\label{sec:related}

\paragraph{Linear erasure and its limits.} INLP \citep{ravfogel2020inlp}, RLACE
\citep{ravfogel2022rlace} and LEACE \citep{belrose2023leace} remove linearly available
information; linear erasure does not stop nonlinear adversaries
\citep{ravfogel2022kernel}, which motivates nonlinear erasers
\citep{akbari2025obliviator,simai2026nonlinear} and manifold-aware erasure
\citep{avitan2026mance}. \citet{holstege2025preserving} preserve task information under
linear removal. \citet{chowdhury2025fundamental} derive information-theoretic limits of
perfect erasure in the population. Our bound is about a different quantity: what an eraser
estimated from $n$ labels can achieve. \citet{he2026erasingwrong} note that LEACE's guarantee
holds on its fitting sample and sketch how the residual mean difference scales with $d/n$;
they do not measure leakage as a function of $n$, give a law with constants, or prove a
lower bound for higher-rank erasers. \citet{jin2026coordinates} show that INLP's count of
removed directions depends on the coordinate system, which is the affine-equivariance
issue our theorem builds on. In classical discriminant analysis, the cost of estimating
the discriminant direction in high dimensions is well studied
\citep{bickel2004some}; we transfer that view to erasure. Our lower bound uses standard
tools of invariant decision theory: an equivariant procedure has constant risk on each
orbit of the transformation group, its risk equals a Bayes risk under the invariant prior,
and a Bayes risk lower-bounds the worst-case risk of every procedure
\citep{lehmann1998theory,eaton1989group}. The posterior of a direction under that prior is
a von Mises--Fisher law \citep{mardia2000directional}.

\paragraph{Probing protocols.} \citet{hewitt2019control} argue that probe accuracy needs
controls, \citet{kumar2022probing} show that probes trained under correlation are
unreliable for removal, and \citet{liu2026probe} show that probe settings can reverse
conclusions drawn from the same hidden states. The in-sample artefact of
Section~\ref{sec:illusion} is a protocol failure of the same kind.

\paragraph{Sparse autoencoders for debiasing.} SHIFT \citep{marks2024sparse} removes SAE
features judged to encode a spurious attribute; SCR \citep{karvonen2024scr} automates the
selection inside SAEBench \citep{karvonen2025saebench}, and \citet{chanin2026reliable} find
SCR sensitive to the evaluation probe. Select-and-Project \citep{barbalau2025selectproject}
projects out SAE encoder directions; we use its rank-$k$ form as a control. SAE features
transfer unevenly across datasets \citep{heindrich2025generalize}, lose to simple baselines
under scarcity and shift \citep{kantamneni2025useful}, vary with the training seed
\citep{paulo2025samedata}, and do not always beat random baselines
\citep{korznikov2026sanity}; ICA recovers interpretable directions as well
\citep{liu2026lens}. These results motivate our comparison of the SAE with classical
dictionaries fitted on the same unlabelled data.

\section{Setup}\label{sec:setup}

\paragraph{Models, data and attributes.} We use Pythia-70M-deduped
\citep{biderman2023pythia}, residual stream after block 3 of 6 ($d = 512$), and
Qwen2.5-0.5B \citep{qwen2024qwen25}, residual stream after block 15 of 24 ($d = 896$). A
text is represented by the mean of its token vectors (at most 128 tokens). Bias in Bios
\citep{dearteaga2019biasinbios} is restricted to \emph{professor} and \emph{nurse}, with
gender as the attribute $s$ and profession as the task label $y$. CivilComments
\citep{borkan2019nuanced}, in its WILDS version \citep{koh2021wilds}, is restricted to
comments that mention exactly one of Black or White identity, with that identity as $s$
and toxicity as $y$. A synthetic corpus of templated sentences, with disjoint vocabularies
for $s$ and $y$, gives a setting where the attribute is carried by a few words. For each
dataset the \emph{erasure pool} has $s$ independent of $y$: all four $(y, s)$ cells are cut
to the same size, giving 3008 examples for Bias in Bios and 4840 for CivilComments; the
synthetic pool has 24{,}000.

\paragraph{Protocol and leakage.} In each of ten repetitions we cut from the shuffled pool
a probe-training set and a probe-test set (750 examples each; 2000 for synthetic) and,
from the rest, a class-balanced fitting set of size $n$. The edit is fitted on the fitting
set only. A fresh logistic probe (standardised inputs, $C = 1$) is trained on the edited
probe-training set and scored on the edited probe-test set; its accuracy is the
\emph{held-out leakage}. The \emph{in-sample} protocol fits the edit on the union of the
two probe sets instead (Figure~\ref{fig:overview}a). \emph{Retention} is the held-out
accuracy of a probe for $y$ on the edited data.

\paragraph{Residual separation.} Let $\delta$ be the difference of the class means of $s$
and $\Sigma$ the within-class covariance, both estimated on the whole pool and used as the
population reference. The separation is $D^2 = \delta^\top\Sigma^{-1}\delta$. For a linear
edit $x \mapsto c + A(x - c)$ the residual separation is
\begin{equation}\label{eq:residual}
R(A) = \frac{(A\delta)^\top (A\Sigma A^\top)^{+} (A\delta)}{D^2},
\end{equation}
the fraction of the separation the edit leaves. Held-out leakage is close to a monotone
function of $R$: across every edit, rank and $n$ in the three Pythia settings, their
Spearman correlation is 0.97 to 0.99 (Appendix~\ref{app:capture}). $R$ is the quantity our theory
predicts. Because the reference statistics come from the whole pool, which contains the
fitting set, an estimate from $n$ fitting examples is correlated with the reference; we
account for this in Section~\ref{sec:law}. LEACE's covariance shrinkage, the probe's $C$
and the SAE sparsity were fixed before any experiment.

\paragraph{Edits.} \emph{LEACE} (rank one for binary $s$, covariance shrinkage $10^{-2}$)
and \emph{mean-difference projection} are the prior-free baselines. The \emph{atom span}
ranks SAE latents by $|w^\top d_i|\,\mathbb{E}[z_i]$, with $w$ a logistic probe for $s$
fitted on the $n$ labels, $d_i$ the unit decoder atom and $\mathbb{E}[z_i]$ the mean
activation, and projects out the span of the top $k$ atoms:
$x \mapsto x - Q_kQ_k^\top(x - \hat\mu)$ with $Q_k = \mathrm{orth}(d_{i_1}, \dots, d_{i_k})$.
The \emph{hybrid} applies the atom span and then LEACE. We use TopK SAEs
\citep{gao2024scaling} with 40 active latents, three seeds per model, trained on token
activations from unlabelled text of the same source (width 4096 for Pythia, 8192 for
Qwen), and three public Pythia SAEs from SAEBench trained on general text
(Appendix~\ref{app:details}).
\ifdefined\aiusenote\aiusenote\fi

\section{The in-sample illusion}\label{sec:illusion}

Under the in-sample protocol LEACE gives leakage of 0.33 to 0.40, below chance, in all five
model and dataset settings (Table~\ref{tab:illusion}). Below-chance accuracy does not mean
the attribute is gone. It means the probe's training and test halves disagree in a
systematic way, and the eraser makes them disagree.

Split the probe pool into halves $A$ and $B$ of equal size and class balance, with
class-mean differences $\Delta_A = \Delta + e$ and $\Delta_B = \Delta - e$, where $\Delta$
is the pooled difference and $e$ the sampling error. Mean-difference projection fitted on
the pool removes the direction of $\Delta$ with a projector $P$, which leaves
$P\Delta_A = Pe$ and $P\Delta_B = -Pe$. The residual class difference in $A$ is exactly the
negative of the one in $B$, so a probe trained on $A$ predicts $B$ backwards. LEACE behaves
the same way because it zeroes the cross-covariance of the whole pool. INLP, which removes
probe directions fitted on the pool, shows a weaker form of the effect; SAE trimming, whose
atoms are not fitted to the pool, shows none.

\begin{table}[t]
\caption{Leakage of LEACE and INLP under the two protocols. In-sample: edit fitted on the
probe's own pool. Held-out: edit fitted on separate examples, at $n = 50$ and at the
largest $n$ available (1508 for Bias in Bios, 3340 for CivilComments, 20{,}000 for
synthetic). Means over ten repetitions}
\label{tab:illusion}
\centering
\footnotesize
\setlength{\tabcolsep}{3pt}
\fitwidth{%
\begin{tabular}{lcccccc}
\toprule
 & None & \multicolumn{3}{c}{LEACE} & \multicolumn{2}{c}{INLP} \\
\cmidrule(lr){3-5}\cmidrule(lr){6-7}
Setting & & in-sample & $n{=}50$ & max $n$ & in-sample & max $n$ \\
\midrule
Pythia, Bias in Bios & 0.985 & 0.369 & 0.936 & 0.628 & 0.723 & 0.854 \\
Qwen, Bias in Bios & 0.902 & 0.402 & 0.880 & 0.674 & 0.676 & 0.811 \\
Pythia, CivilComments & 0.778 & 0.361 & 0.754 & 0.554 & 0.435 & 0.587 \\
Qwen, CivilComments & 0.790 & 0.334 & 0.771 & 0.547 & 0.552 & 0.690 \\
Pythia, synthetic & 1.000 & 0.391 & 0.983 & 0.537 & 0.739 & 0.801 \\
\bottomrule
\end{tabular}}
\end{table}

\section{A label-count law for held-out leakage}\label{sec:law}

On held-out data, LEACE leaves most of the attribute when $n$ is small: at $n = 50$ leakage
is 0.75 to 0.98 (Table~\ref{tab:illusion}). The reason is that a rank-one eraser removes an
\emph{estimated} direction. In whitened coordinates the attribute direction is
$z = \Sigma^{-1/2}\delta$ with $|z|^2 = D^2$, and the estimate from $n/2$ examples per class
is $z + \epsilon$ with $\epsilon \sim \mathcal{N}(0, \sigma^2 I_d)$ under a Gaussian model,
$\sigma^2 = 1/n_1 + 1/n_0$ for $n_1$ and $n_0$ examples of the two classes ($4/n$ when
balanced). Removing the estimate leaves $R = \sin^2\angle(z, z + \epsilon)$, whose
expectation is
\begin{equation}\label{eq:law}
\begin{split}
r_1(n) &= \mathbb{E}\!\left[\frac{Q}{Q + W}\right]\\
&= 1 - \mathbb{E}_Z\!\int_0^\infty W e^{-tW}\,(1 + 2\sigma^2 t)^{-\frac{d-1}{2}}\,dt,
\end{split}
\end{equation}
with $W = (D + \sigma Z)^2$, $Q \sim \sigma^2\chi^2_{d-1}$ and $Z \sim \mathcal{N}(0,1)$
independent (Proposition~\ref{prop:closed} in Appendix~\ref{app:proofs}). The integral is
one-dimensional and cheap to evaluate. A second-order expansion gives the closed form
\begin{equation}\label{eq:lawclosed}
r_1(n) \approx \frac{d-1}{d}\,\frac{1}{1+\tau} + \frac{2(d-1)\,\tau}{d^2(1+\tau)^3},
\end{equation}
with $\tau = nD^2/(4d)$, whose error is below $2\times10^{-3}$ for $d \ge 10$ and below $10^{-4}$ for $d \ge 60$
over the regimes we checked (Appendix~\ref{app:proofs}). For $d$ in the hundreds,
$r_1(n) \approx 1/(1 + nD^2/4d)$ to within 0.002.

For a binary attribute the law describes LEACE exactly, whatever covariance estimate
LEACE uses. LEACE's eraser is an oblique projection whose null space is the direction of
the estimated cross-covariance, which is proportional to the estimated mean
difference $\hat\delta$. By Lemma~\ref{lem:subspace} the residual separation depends only
on that null space, so every LEACE variant, mean-difference projection and the oracle
that whitens with the true $\Sigma$ leave the same $R$. On Pythia, with LEACE shrinkage of
$10^{-2}$, $10^{-1}$ and $0.5$, Ledoit--Wolf shrinkage and mean-difference projection, the
residuals agree to three decimals at every $n$ (Appendix~\ref{app:shrink}). Shrinkage
therefore does not act as a prior on $R$.

If a fixed subspace $\mathcal{A}$ of dimension $k_A$ is removed first, leaving a fraction
$r_A$, and LEACE is fitted in its complement, the same argument gives
$r_H(n) = r_A\, r_1(n; r_A D^2, d - k_A)$, the law with separation $r_A D^2$ in $d - k_A$
dimensions.

We estimate $D^2$ once per setting from the unedited data, through the accuracy of linear
discriminant analysis, $D = 2\Phi^{-1}(\mathrm{acc})$, and predict $R$ for LEACE and for the
hybrid at every $n$ and $k$ without further fitting. The reference statistics are computed
on a pool of size $N$ that contains the fitting set, so the estimate's error relative to
the reference has variance $4(1/n - 1/N)$ rather than $4/n$; we use the corresponding
$n_{\mathrm{eff}} = (1/n - 1/N)^{-1}$, a finite-population correction that matters only
when $n$ is a sizeable fraction of $N$. Table~\ref{tab:lawerr} reports the errors. Across
311 distinct points in five settings and one public-dictionary variant, the mean absolute
error is 0.009 (95\% interval 0.004 to 0.015 from a bootstrap over settings), the median
0.004 and the largest 0.109. Only 35 of the points are pure predictions from $n$, $d$ and
$D^2$ (the LEACE points); the 276 hybrid points also use the measured residual $r_A$ of the
atom span. The law overestimates the residual on average in every setting (bias $+0.008$).
On Pythia with Bias in Bios the error is 0.001 to 0.004; on Qwen it is largest, up to
0.109 on CivilComments, where LEACE leaves less than the law predicts at small $n$. We do
not have a derivation of this gap; non-Gaussian, strongly anisotropic activations are a candidate.
Without the finite-population correction the mean error doubles, to 0.017.

The law turns a vague concern about sample size into a number a practitioner can compute
before collecting labels. Inverting it, LEACE needs $n \approx 4d(1/r - 1)/D^2$ labels to
reach residual $r$. Table~\ref{tab:calculator} gives these numbers; on CivilComments, where
$D^2$ is about 5, halving the separation already takes 419 labels on Pythia.

\begin{figure}[t]
\centering
\includegraphics[width=\linewidth]{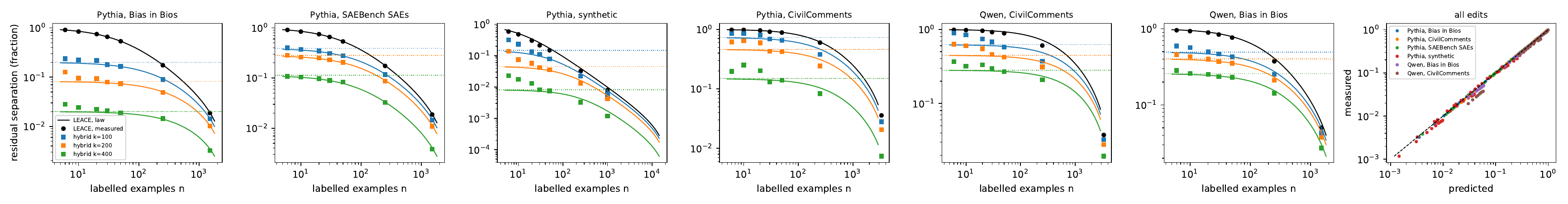}
\caption{Predicted against measured residual separation for LEACE and the hybrid, over
every $n$ and $k$ (311 distinct points). The prediction uses Eq.~\eqref{eq:lawclosed} with
$D^2$ estimated once per setting from unedited data and $n_{\mathrm{eff}}$ as in the text}
\label{fig:law}
\end{figure}

\begin{table}[t]
\caption{Errors of the label-count law (prediction minus measurement), with the exact
expectation of Eq.~\eqref{eq:law} and $n_{\mathrm{eff}}$. LEACE points are pure predictions;
hybrid points also use the measured residual of the atom span. MAE: mean absolute error.
The SAEBench variant shares its LEACE points with Pythia, BiB}
\label{tab:lawerr}
\centering
\footnotesize
\setlength{\tabcolsep}{4pt}
\fitwidth{%
\begin{tabular}{lcccccc}
\toprule
 & \multicolumn{3}{c}{LEACE} & \multicolumn{3}{c}{Hybrid} \\
Setting & MAE & Max & Bias & MAE & Max & Bias \\
\midrule
Pythia, BiB & 0.004 & 0.011 & $+$0.001 & 0.001 & 0.004 & $+$0.000 \\
Pythia, BiB, SAEBench & -- & -- & -- & 0.002 & 0.008 & $+$0.000 \\
Pythia, CC & 0.009 & 0.021 & $+$0.006 & 0.005 & 0.016 & $+$0.002 \\
Pythia, synthetic & 0.027 & 0.046 & $+$0.027 & 0.006 & 0.035 & $+$0.005 \\
Qwen, BiB & 0.018 & 0.035 & $+$0.018 & 0.008 & 0.032 & $+$0.008 \\
Qwen, CC & 0.033 & 0.109 & $+$0.033 & 0.022 & 0.108 & $+$0.022 \\
\midrule
All (35 / 276 points) & 0.018 & 0.109 & $+$0.017 & 0.007 & 0.108 & $+$0.006 \\
\bottomrule
\end{tabular}}
\end{table}

\begin{table}[t]
\caption{Labels LEACE needs to leave a residual separation $r$ on new data, from the exact
law, Eq.~\eqref{eq:law}, with the true $d$. $D^2$ is the unedited separation. $k^*$ is the
smallest number of dimensions a label-only eraser must remove to reach $r = 0.1$ with 50
labels (Corollary~\ref{cor:k}, with $r_1(50)$ from Eq.~\eqref{eq:law}). On Qwen the law
overestimates the residual (Table~\ref{tab:lawerr}), so these entries are conservative}
\label{tab:calculator}
\centering
\footnotesize
\setlength{\tabcolsep}{4pt}
\fitwidth{%
\begin{tabular}{lrrrrr}
\toprule
Setting & $D^2$ & $r{=}0.5$ & $r{=}0.2$ & $r{=}0.1$ & $k^*$ \\
\midrule
Pythia, Bias in Bios & 34.8 & 59 & 236 & 529 & 418 \\
Qwen, Bias in Bios & 19.0 & 189 & 755 & 1699 & 783 \\
Pythia, CivilComments & 4.9 & 419 & 1675 & 3767 & 455 \\
Qwen, CivilComments & 5.4 & 662 & 2648 & 5956 & 800 \\
Pythia, synthetic & 197.9 & 11 & 42 & 93 & 214 \\
\bottomrule
\end{tabular}}
\end{table}

\section{Removing more dimensions: a lower bound}\label{sec:bound}

A natural response to Eq.~\eqref{eq:law} is to remove more than one direction. We show that
without prior knowledge this helps little.

\paragraph{Definitions.} An \emph{eraser of rank $d - k$} is a map
$x \mapsto c + A(x - c)$ with $A$ of rank $d - k$. Lemma~\ref{lem:subspace}
(Appendix~\ref{app:proofs}) shows that every linear eraser, including LEACE, INLP,
projections and their compositions, acts on the separation exactly as removing a
$k$-dimensional subspace in whitened coordinates. A \emph{procedure} maps the labelled
sample, and possibly independent randomness, to an eraser. It is \emph{label-only} if it
uses no other data. It is \emph{affine-equivariant} if transforming the data by an
invertible affine map transforms the eraser in the same way (in distribution, for a
randomised procedure). LEACE without shrinkage and whitened mean-difference projection
are affine-equivariant; INLP with a regularised probe and LEACE with shrinkage are
label-only but not equivariant. An equivariant procedure has no preferred directions: it
cannot know in advance where the attribute lies. We write $r_1(n)$ for the law of
Eq.~\eqref{eq:law}.

\begin{theorem}\label{thm:bound}
Let $x \mid s \sim \mathcal{N}(\mu + (s - \tfrac12)\delta, \Sigma)$ with $\Sigma \succ 0$
and separation $D^2 = \delta^\top\Sigma^{-1}\delta$, and let $T$ be a label-only procedure
that maps $n_1$ and $n_0$ examples of the two classes to an eraser of rank at least
$d - k$.
\begin{enumerate}
\item (Worst case.) $\displaystyle \sup_{\mu,\,\delta,\,\Sigma:\ \delta^\top\Sigma^{-1}\delta = D^2}
\mathbb{E}[R(T)] \;\ge\; r_1(n)\,\frac{d - k}{d - 1}.$
\item (Equivariant procedures.) If $T$ is affine-equivariant, then
$\mathbb{E}[R(T)] \ge r_1(n)(d - k)/(d - 1)$ for every $\mu$, $\delta$ and $\Sigma$ with
separation $D^2$.
\item (Tightness.) If $\Sigma$ is known, removing $\Sigma^{-1/2}\hat\delta$ together with
$k - 1$ directions drawn uniformly from its orthogonal complement, in $\Sigma$-whitened
coordinates, has risk exactly $r_1(n)(d - k)/(d - 1)$ for every $\delta$. The bound in
(1) is then the minimax risk. For $k = 1$ no knowledge of $\Sigma$ is needed: every eraser
whose null space is spanned by $\hat\delta$, including LEACE, has risk exactly $r_1(n)$.
\end{enumerate}
\end{theorem}

The proof (Appendix~\ref{app:proofs}) restricts attention to $\Sigma = I$. There the
Bayes risk under a uniform prior on the sphere of directions lower-bounds the worst-case
risk of every procedure, which gives (1). Equivariance makes the risk constant on the
sphere, so it equals the Bayes risk, which gives (2). Given the data, the posterior of
the direction is a von Mises--Fisher law centred on the estimate, so its second moment
has one eigenvalue $a$ along the estimate and $d - 1$ equal eigenvalues $b$. By Ky Fan's
maximum principle \citep{fan1949theorem}, a $k$-dimensional subspace captures at most
$a + (k - 1)b$, which gives
\begin{equation}\label{eq:bound}
\mathbb{E}[R] \;\ge\; r_1(n)\,\frac{d - k}{d - 1}.
\end{equation}
A procedure can beat the bound only for
some directions, the ones its built-in preferences favour. We call such preferences a
\emph{prior}.

\begin{corollary}\label{cor:k}
To reach $\mathbb{E}[R] \le r$ for every attribute direction with $n$ labels, a label-only
eraser must remove at least $k \ge 1 + (d - 1)(1 - r/r_1(n))$ dimensions.
\end{corollary}

\begin{corollary}\label{cor:leak}
Under the conditions of Theorem~\ref{thm:bound}(1), the accuracy
$L = \Phi(\sqrt{R\,D^2}/2)$ of the best linear probe after the edit satisfies
$\sup \mathbb{E}[L] \ge \tfrac12 + \big(\Phi(D/2) - \tfrac12\big)\, r_1(n)(d - k)/(d - 1)$,
and the same holds for every direction under (2).
\end{corollary}

Corollary~\ref{cor:leak} follows because $L$ is a concave function of $R$, so it lies
above its chord (Appendix~\ref{app:proofs}). It is weak: when $D^2$ is large, leakage
stays near 1 while $R$ falls a long way, which is why we measure $R$. A lower bound on
$\mathbb{E}[R]$ does not give a lower bound on expected leakage through Jensen's inequality,
which points the other way.

Beyond the first direction, each removed dimension buys only $r_1(n)/(d - 1)$ of residual.
On Pythia with Bias in Bios the exact law gives $r_1(50) = 0.540$, so a residual of 0.1
requires removing at least 418 of 512 dimensions; with the rank-one residual measured on
the real activations, $0.524$, the number is 415. Table~\ref{tab:calculator} lists $k^*$
for every setting.

\begin{figure*}[t]
\centering
\includegraphics[width=0.85\linewidth]{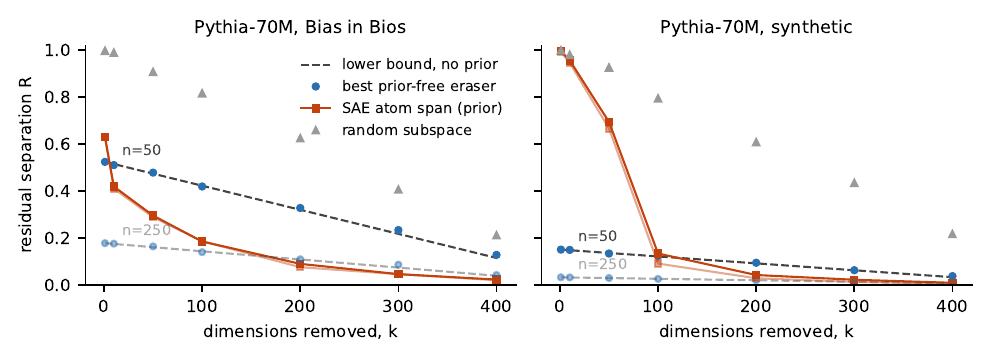}
\caption{Residual separation against the number of removed dimensions $k$, with the
population metric, at $n = 50$ (dark) and $n = 250$ (light). Dashed: the lower bound of
Theorem~\ref{thm:bound}. Circles: the construction that attains it. Squares: the SAE atom
span, ranked with the same $n$ labels. Triangles: random subspaces. Means over three
repetitions}
\label{fig:bound}
\end{figure*}

\paragraph{The bound on real activations.} We whiten real Pythia activations with the
pool's within-class covariance and run the construction that attains the bound, removing
the estimated direction and $k - 1$ random orthogonal directions. Over $n \in \{10, 50,
250, 1000\}$ and $k$ from 1 to 400, the measured residual is within 0.022 of the bound on
Bias in Bios and on the synthetic corpus (median gap 0.003 and 0.0004;
Figure~\ref{fig:bound}). Here the bound uses the measured rank-one residual. Real
activations need not be Gaussian, yet the bound describes these closely.

\paragraph{When the bound does not apply.} The theorem covers procedures that use only the
labelled sample. Unlabelled data change this. Their covariance is
$\Sigma + \delta\delta^\top/4$: the attribute adds a spike along its own direction, so the
unlabelled covariance carries information about where the attribute lies. In simulation,
whitening with 2000 unlabelled points lets the same construction beat the bound at small
$n$ (0.058 against 0.071 at $d = 60$, $n = 120$, $k = 30$; Appendix~\ref{app:sims}). The
next section uses a much stronger prior.

\section{Beating the bound with a subspace prior}\label{sec:prior}

A dictionary learned from unlabelled activations supplies directions before any label is
seen. If the attribute direction lies close to the span of a few of its atoms, the labels
need only rank the atoms, not estimate a direction in $d$ dimensions.

\paragraph{Against the bound.} With 50 labels and $k = 200$, the atom span of our Pythia
SAEs leaves a residual of 0.090 on Bias in Bios, against a bound of 0.320 (computed with
the measured rank-one residual); on the synthetic
corpus it leaves 0.042 against 0.092 (Figure~\ref{fig:bound}). Its residual barely changes
with $n$, because the subspace is fixed by the dictionary. The SAEBench dictionaries,
trained on general text, leave 0.285, just below the bound. On Qwen, our SAEs leave 0.400
against 0.579 on Bias in Bios and 0.458 against 0.690 on CivilComments (five
repetitions). So the gain depends on how well the dictionary covers the attribute in the
target domain.

\paragraph{Leakage.} Table~\ref{tab:atomspan} gives held-out leakage at $n = 50$. The atom
span beats LEACE in all seven settings, in every repetition in six of them and in eight of
ten with the SAEBench dictionaries on CivilComments (two-sided sign test $p = 0.002$ for
10 of 10 and $p = 0.11$ for 8 of 10; after a Holm correction over the seven settings the
six 10-of-10 results remain significant at 0.05 and the 8-of-10 result does not). LEACE
needs between 106 and 739 labels to match it. The rank $k = 200$ was fixed before these
runs, not tuned on the probe-test set. Two controls of the same rank do almost nothing: a random subspace and the span of
random atoms lower leakage by at most 0.04. The encoder rows of the same
latents, the rank-$k$ form of Select-and-Project, remove less than the decoder atoms in
every setting. The edit costs 0.7 to 2.9 points of retention at $k = 200$. Adding LEACE on
top (the hybrid) gives lower leakage than LEACE alone at every $n$ in all seven settings,
for example 0.576 against 0.628 at $n = 1508$ on Pythia with Bias in Bios; on Qwen with
CivilComments the two are equal at the largest $n$ (0.546 against 0.547).

\begin{table*}[t]
\caption{Held-out leakage at $n = 50$ for rank-200 edits. ``Enc.\ span'': encoder rows of
the same latents. ``Random'': a random subspace. ``LEACE $n$'': labels LEACE needs to match
the atom span (interpolated). ``Wins'': repetitions in which the atom span beats LEACE.
``Cost'': drop in retention, in points. BiB: Bias in Bios; CC: CivilComments. Ten repetitions}
\label{tab:atomspan}
\centering
\footnotesize
\fitwidth{%
\begin{tabular}{lcccccccc}
\toprule
Setting & None & LEACE & \shortstack{Atom\\span} & Hybrid & \shortstack{Enc.\\span} & Random & \shortstack{LEACE\\$n$} & \shortstack{Wins /\\cost} \\
\midrule
Pythia, BiB & 0.985 & 0.936 & 0.696 & 0.691 & 0.913 & 0.983 & 739 & 10 / 2.5 \\
Pythia, BiB, SAEBench & 0.985 & 0.936 & 0.891 & 0.845 & 0.966 & 0.983 & 119 & 10 / 0.8 \\
Qwen, BiB & 0.902 & 0.880 & 0.796 & 0.788 & 0.869 & 0.889 & 346 & 10 / 1.7 \\
Pythia, CC & 0.778 & 0.754 & 0.664 & 0.653 & 0.698 & 0.735 & 486 & 10 / 2.9 \\
Pythia, CC, SAEBench & 0.778 & 0.754 & 0.729 & 0.711 & 0.737 & 0.735 & 106 & 8 / 1.9 \\
Qwen, CC & 0.790 & 0.771 & 0.667 & 0.659 & 0.741 & 0.772 & 524 & 10 / 1.9 \\
Pythia, synthetic & 1.000 & 0.983 & 0.915 & 0.887 & 1.000 & 1.000 & 155 & 10 / 0.7 \\
\bottomrule
\end{tabular}}
\end{table*}

\paragraph{Is the SAE special?} No. We fit PCA, ICA, $k$-means (512 and 4096 centroids)
and classical sparse dictionary learning on the same unlabelled token activations the SAE
was trained on, rank their directions with the same 50 labels, and compare the best
leakage each reaches within a retention cost of 2.5 points (Table~\ref{tab:bases}). To keep
the choice of $k$ from using the data it is scored on, $k$ is chosen for each repetition
from the other repetitions and the leakage of the held-out repetition is reported; choosing
$k$ on all repetitions at once changes no entry by more than 0.033 and changes no ranking.
On Bias in Bios the SAE decoder is best (0.696 with the generic score and 0.729 with its own
ranking, against 0.810 for dictionary learning). On the
synthetic corpus dictionary learning is best (0.784 against 0.912 for the SAE with its own
ranking). On CivilComments $k$-means (0.650) and even a random over-complete frame ranked
with the labels (0.669) beat the SAE decoder (0.716); there the task probe is weak (0.61
unedited retention), so the cost budget barely constrains any basis. The ranking rule
matters as much as the basis: scoring SAE atoms by their projection onto centred data
instead of their mean activation gives 0.635 on CivilComments and 0.802 on synthetic.
A sparse, over-complete basis fitted to unlabelled activations can therefore beat the bound,
and the SAE is one way to get one. It is not the only way: Section~\ref{sec:large} shows that
directions drawn from the high-variance subspace beat the bound too.

\begin{table}[t]
\caption{Best held-out leakage at $n = 50$ within a retention cost of 2.5 points, for
bases fitted on the same unlabelled token activations and ranked with the same labels. The
rank $k$ is chosen on the other repetitions (leave one repetition out); ten repetitions,
five on synthetic.
``SAE dec.\ (alt.)'': SAE atoms with a generic projection score. Pythia-70M}
\label{tab:bases}
\centering
\footnotesize
\setlength{\tabcolsep}{4pt}
\fitwidth{%
\begin{tabular}{lccc}
\toprule
Basis & Bias in Bios & Synthetic & CivilComments \\
\midrule
SAE decoder & 0.729 & 0.912 & 0.716 \\
SAE dec.\ (alt.) & \textbf{0.696} & 0.802 & \textbf{0.635} \\
SAE encoder & 0.913 & 0.984 & 0.648 \\
Dictionary learning & 0.810 & \textbf{0.784} & 0.742 \\
$k$-means, 512 & 0.972 & 0.877 & 0.650 \\
$k$-means, 4096 & 0.919 & 0.839 & 0.693 \\
ICA & 0.900 & 0.863 & 0.722 \\
PCA & 0.963 & 0.938 & 0.715 \\
Random frame & 0.970 & 0.972 & 0.669 \\
\bottomrule
\end{tabular}}
\end{table}

\paragraph{How much do the labels do?} The atom span works with very few labels: on Pythia
with Bias in Bios, ten labels give 0.705 where LEACE fitted on the same ten leaves 0.977.
Part of this needs no labels at all. Ranking atoms by the mean absolute projection of
unlabelled centred activations gives 0.737 at a cost of 2.3 points on Bias in Bios. On
CivilComments the best unlabelled ranking matches the 50-label atom span on Pythia (0.662
against 0.671) and comes within 0.03 on Qwen (0.686 against 0.656).
Gender, and to a lesser degree racial identity, appear to be prominent features of these
representations, and a dictionary isolates them without supervision. On the synthetic corpus every label-free ranking of the atoms
leaves 0.99 or more, and the labels do the work (Appendix~\ref{app:lowlabel}). By contrast,
giving LEACE the unlabelled covariance does not help: at $n = 50$ its leakage changes by
$-0.001$ to $+0.023$ across five settings. The spike in the unlabelled covariance is
informative, but a rank-one eraser cannot use it.

\section{A larger model and other attributes}\label{sec:large}

The settings above use small models and one attribute per dataset. We repeat the main
measurements on larger pools from Bias in Bios: three pairs of occupations with 24{,}000
biographies each, and three models, Pythia-70M, Qwen2.5-0.5B and Gemma-2-2B
\citep{gemma2024gemma2}. Each pool is used twice, once with gender as the attribute and once
with profession, which gives 18 settings. The dictionaries are public: a SAEBench SAE for
Pythia and a Gemma Scope SAE \citep{lieberum2024gemmascope} for Gemma. We have none for Qwen.
$D^2$ is measured from the pool's class means and within-class covariance.
Appendix~\ref{app:details} gives the details.

\begin{figure*}[t]
\centering
\includegraphics[width=\linewidth]{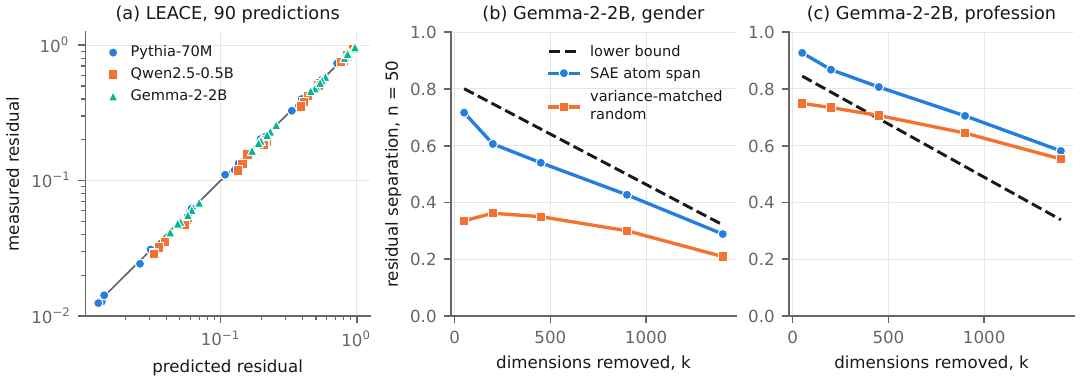}
\caption{Larger pools. (a) Predicted against measured residual separation of LEACE in 18
settings and five values of $n$. (b, c) Residual separation on Gemma-2-2B at $n = 50$ against
the number of removed dimensions, for gender and for profession, averaged over three
occupation pairs. The lower bound uses the measured rank-one residual. The variance-matched
random subspace removes as much variance as the atom span}
\label{fig:large}
\end{figure*}

\paragraph{The law and the bound hold.} Over 90 averages (18 settings, five values of $n$
from 10 to 4000), Eq.~\eqref{eq:lawclosed} predicts LEACE's residual with mean absolute
error 0.008 (95\% interval 0.006 to 0.010 from a bootstrap over settings) and largest error
0.039 (Figure~\ref{fig:large}a). All 90 are pure predictions from $n$, $d$, $N$ and $D^2$.
The error is 0.004 on Gemma, 0.007 on Pythia and 0.014 on Qwen, where the law again
overestimates the residual. The construction that attains the bound stays within 0.021 of it
over 390 combinations of setting, $n$ and $k$ (median gap 0.001).

\paragraph{The dictionary beats the bound for gender and not for profession.}
Table~\ref{tab:large} gives the results at $n = 50$ and $k = 200$. For gender the atom span
leaves less than the bound in all 15 repetitions on Pythia and all 15 on Gemma. For
profession it does so in none of the 30, and on Gemma it leaves no less than LEACE does. The
theorem allows this pattern: a prior helps only for the directions it favours. On Gemma the
advantage for gender also shrinks as $k$ grows: at $k = 1400$ the atom span leaves 0.289 and
the bound is 0.321 (Figure~\ref{fig:large}b).

\begin{table*}[t]
\caption{Larger pools at $n = 50$ and $k = 200$. ``Atoms'': SAE atom span. ``Var.'': random
subspace that removes the same variance. The bound uses the measured rank-one residual. Means
over three occupation pairs and five repetitions}
\label{tab:large}
\centering
\footnotesize
\setlength{\tabcolsep}{3pt}
\fitwidth{%
\begin{tabular}{llcccccccccccc}
\toprule
 & & \multicolumn{4}{c}{Residual separation} & \multicolumn{4}{c}{Leakage} & \multicolumn{4}{c}{Retention} \\
\cmidrule(lr){3-6}\cmidrule(lr){7-10}\cmidrule(lr){11-14}
Model & Attribute & LEACE & Bound & Atoms & Var. & None & LEACE & Atoms & Var. & None & LEACE & Atoms & Var. \\
\midrule
Pythia-70M & gender & 0.560 & 0.342 & 0.247 & 0.177 & 0.990 & 0.954 & 0.876 & 0.839 & 0.919 & 0.916 & 0.889 & 0.820 \\
Pythia-70M & profession & 0.743 & 0.454 & 0.712 & 0.346 & 0.919 & 0.888 & 0.882 & 0.819 & 0.990 & 0.989 & 0.908 & 0.840 \\
Gemma-2-2B & gender & 0.818 & 0.748 & 0.606 & 0.362 & 0.988 & 0.977 & 0.943 & 0.933 & 0.952 & 0.951 & 0.944 & 0.943 \\
Gemma-2-2B & profession & 0.864 & 0.789 & 0.868 & 0.734 & 0.952 & 0.942 & 0.942 & 0.943 & 0.988 & 0.988 & 0.961 & 0.931 \\
\bottomrule
\end{tabular}}
\end{table*}

\paragraph{High variance explains much of the effect.} The atom span removes a large share of
the total variance, 58 to 90\% in Table~\ref{tab:large}. As a control we draw a random
$k$-dimensional subspace from the span of the top $m$ principal directions, with $m$ chosen so
that both edits remove the same variance. The control's directions use no labels. It leaves a
smaller residual than the atom span in 59 of 60 repetitions. In three of the four rows it also
keeps less of the task, by 3 to 7 points of retention; for gender on Gemma it matches the atom
span in retention (0.943 against 0.944) and has slightly lower leakage. In the settings of
Section~\ref{sec:prior} the control leaves a smaller residual on the synthetic corpus and in
both Qwen settings, again with lower retention (by 6 to 17 points). Pythia with Bias in Bios and our own
dictionary is the exception: there the atom span is better on both counts (residual 0.086
against 0.169, retention 0.890 against 0.834). So a low residual alone does not show that a
dictionary has found the attribute. What the dictionary usually adds is that more of the task
survives.

\section{What the prior costs}\label{sec:cost}

\begin{figure*}[t]
\centering
\includegraphics[width=0.95\linewidth]{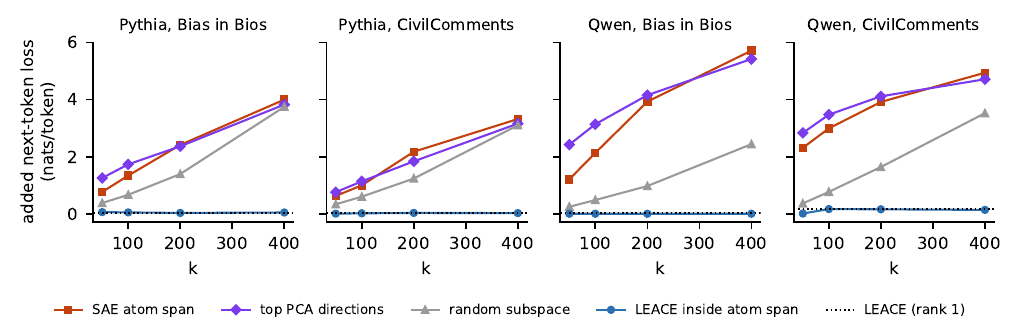}
\caption{Increase in next-token loss when each edit is applied inside the model, against
the number of removed dimensions $k$. Dotted line: LEACE (rank one). Means over three
repetitions on held-out text (base loss 3.0 to 4.4 nats per token)}
\label{fig:cost}
\end{figure*}

Retention measures what a downstream probe can still read. It does not measure what the
model can still do. We insert each edit as a hook on the residual stream at the edited
layer and measure the increase in next-token cross-entropy on held-out text
(Figure~\ref{fig:cost}). LEACE adds 0.02 to 0.17 nats per token. The atom span at $k = 200$
adds 2.2 to 3.9 nats, more than a random subspace of the same rank (1.0 to 1.6) and about as
much as removing the top 200 principal directions (1.8 to 4.2). Restricting LEACE to the
atom span costs almost nothing (at most 0.17 nats) but also removes almost nothing: it lowers
leakage by at most 0.012 at $n = 50$. On Gemma-2-2B, with gender as the attribute and
professor and physician biographies as text, the atom span at $k = 200$ adds 1.0 nats to a
base loss of 2.5, a random subspace adds 0.03 and LEACE 0.002. Here 200 is 9\% of the
dimensions; at $k = 900$ (39\%) the atom span adds 4.5 nats. The atom span removes the linearly decodable attribute at small $n$ because it removes a large,
high-variance part of the representation that happens to contain the attribute, and the
language model uses that part. A downstream probe for profession or toxicity survives
because those labels lie largely outside the span.

So the dictionary prior fits uses where the representation is consumed by a separate
classifier, such as fair classification on frozen features. It does not fit editing the
model's own forward pass, where it raises
next-token loss by 40\% of the base loss or more.

\section{Debiasing and erasure are different outcomes}\label{sec:ood}

The usual reason to erase an attribute is to stop a classifier from using it. We train
task classifiers on 3000 examples in which $s$ predicts $y$ perfectly and measure accuracy
on a balanced held-out set after each edit. On Pythia with Bias in Bios, LEACE raises
accuracy from 0.647 to 0.903 with 250 labels, 0.922 with 1000 and 0.926 with 3008: most of
the gain is in place while held-out leakage is still about 0.66. On CivilComments the
outcome keeps improving with $n$ and has not levelled off at the largest pool (Pythia:
0.561 unedited, 0.596, 0.633 and 0.669 at 250, 1000 and 4840 labels; Qwen: 0.556 to
0.651). So ``the classifier no longer uses the attribute'' can hold at modest $n$ for one
dataset and not another, and neither claim implies ``the attribute has been removed''
(Appendix~\ref{app:ood}).

\section{Discussion}\label{sec:discussion}

\paragraph{A reporting protocol.} Our results suggest five rules for erasure claims.
(i) Fit the edit on data the leakage probe never sees, and treat leakage below 0.5 as a
sign that it did. (ii) Report $n$, and preferably a leakage curve over $n$. (iii) Compare
the measured residual with the label-count law. No label-only method can stay below
$r_1(n)(d-k)/(d-1)$ for every attribute direction, so a method that beats it on a given attribute is using a prior that
favours that attribute's direction, and the prior should be named. Beating the bound is not
enough on its own: a random subspace that removes the same variance should be reported next
to the method. (iv) Report the cost to
the model, not only retention on a downstream probe. (v) Report debiasing and erasure
separately, and check removal with a nonlinear probe. After LEACE with 4000 labels an MLP
reads profession at 0.88 to 0.93 where the linear probe reads 0.58 to 0.67
(Appendix~\ref{app:mlp}).

\paragraph{What is new and what is not.} That estimation noise matters in high dimensions
is classical \citep{bickel2004some}. What we add for erasure is a closed-form law with
constants that predicts held-out results, a lower bound showing that rank alone cannot
compensate for few labels, and a yardstick for priors: the dimensions a prior saves at a
given residual. A dictionary from unlabelled activations provides such a prior for gender
and racial identity but not for profession. The SAE is one choice among several, and the
saving comes with a cost to the model.

\ifdefined\skiplimitations\else
\paragraph{Limitations.} The theory assumes Gaussian classes with a common covariance and
bounds the expected residual separation, not leakage; Corollary~\ref{cor:leak} converts it
into a weak bound on the leakage of the best linear probe. It covers procedures that see
only the labelled sample; unlabelled data and dictionaries are priors and can beat it for
favourable attribute directions. Our measurements concern linear erasure: after LEACE an MLP
still recovers the attribute on the synthetic corpus (0.97) and profession in the
occupation pairs (0.88 to 0.93), so no method here removes a concept in the nonlinear
sense. The largest model has 2.6 billion parameters. We use mean-pooled representations at
one layer per model, and binary attributes on two real benchmarks whose labels treat gender
and racial identity as binary; the additional pools come from one of them, Bias in Bios.
We tested one public SAE per model there, and none on Qwen. We do not know in advance for
which attributes a dictionary will beat the bound. The law overestimates the residual on
Qwen by up to 0.11, and we lack an explanation. The dictionary edit raises next-token loss
by 1.0 to 3.9 nats per token at $k = 200$, so it suits frozen-feature classification and
not editing a model's forward pass.
\fi

\section{Conclusion}\label{sec:conclusion}

A linear concept eraser is an estimate, and its guarantee holds on the data it was
estimated from. On new data a rank-one eraser fitted on $n$ labels leaves a fraction
$r_1(n) \approx 1/(1 + nD^2/4d)$ of the attribute's separation. Without prior knowledge,
removing more dimensions buys little: every label-only eraser leaves at least
$r_1(n)(d - k)/(d - 1)$ for some attribute direction, and this is the minimax risk.
Subspaces learned from unlabelled data beat the bound for the attributes they cover,
which in our tests include gender and racial identity but not profession. They need not come
from a sparse autoencoder, and they cost the model far more than LEACE does. Erasure claims should state the number of labels, use
a held-out probe, compare the result with the bound and with a variance-matched random subspace, and
report the cost to the model;
claims of removal should be checked with nonlinear probes.

\bibliography{refs}
\bibliographystyle{tmlr}

\appendix

\section{Proofs}\label{app:proofs}

Throughout, $x \mid s \sim \mathcal{N}(\mu + (s - \tfrac12)\delta, \Sigma)$ with
$\Sigma \succ 0$, $z = \Sigma^{-1/2}\delta$ and $D^2 = |z|^2$. An eraser is a map
$x \mapsto c + A(x - c)$, and $R(A)$ is defined in Eq.~\eqref{eq:residual}.

\begin{lemma}\label{lem:subspace}
Let $M = \mathrm{range}(\Sigma^{1/2}A^\top)$. Then $R(A)\,D^2 = |P_M z|^2$. An eraser of
rank $d - k$ therefore acts on the separation exactly as removing the $k$-dimensional
subspace $S = M^\perp$ in whitened coordinates: $R(A) = |P_{S^\perp} z|^2/D^2$.
\end{lemma}

\begin{proof}
Write $B = A\Sigma^{1/2}$. Then $A\delta = Bz$ and $A\Sigma A^\top = BB^\top$, so
$R(A)D^2 = z^\top B^\top (BB^\top)^{+} B z = z^\top P_{\mathrm{range}(B^\top)} z$, and
$\mathrm{range}(B^\top) = \mathrm{range}(\Sigma^{1/2}A^\top) = M$.
\end{proof}

\begin{proof}[Proof of Theorem~\ref{thm:bound}]
A randomised procedure is a map from the sample and an independent variable $U$ to an
eraser; every bound below holds conditionally on $U$, so it holds for the procedure. With
$n_1$ and $n_0$ examples per class write $\sigma^2 = 1/n_1 + 1/n_0$.

\emph{Step 1: equivariance makes the risk depend on $D^2$ only.} Let $g(x) = Gx + h$ be
invertible. It maps the parameters to $(G\mu + h, G\delta, G\Sigma G^\top)$ and the sample
accordingly, and an equivariant procedure returns $GAG^{-1}$. With
$O = (G\Sigma G^\top)^{-1/2}G\Sigma^{1/2}$, which is orthogonal, the new whitened direction
is $Oz$ and the new subspace $M$ of Lemma~\ref{lem:subspace} is $OM$, because
$(G\Sigma G^\top)^{1/2}G^{-\top} = O\Sigma^{1/2}$. Hence $|P_{OM}Oz| = |P_M z|$ and the
residual is unchanged. The affine group acts transitively on
$\{(\delta, \Sigma) : \delta^\top\Sigma^{-1}\delta = D^2\}$, so the risk of an equivariant
procedure is constant on this set.

\emph{Step 2: reduction to a Bayes problem at $\Sigma = I$.} Fix $\Sigma = I$ and any
$\mu$, and let $\pi$ be the uniform distribution on $\{\delta : |\delta| = D\}$. For any
label-only procedure,
$\sup_{|\delta| = D}\mathbb{E}_\delta[R] \ge \int \mathbb{E}_\delta[R]\,d\pi(\delta)$, and the
right side is at least the Bayes risk of the best procedure of any kind. A procedure for
the full model is in particular a procedure for this submodel, so a lower bound on the
Bayes risk proves part (1). For an equivariant procedure the risk is constant by Step 1,
so it equals its Bayes risk, and the same lower bound proves part (2).

\emph{Step 3: the posterior.} With $\Sigma = I$ the sample splits into the difference of
class means $\hat\delta \sim \mathcal{N}(\delta, \sigma^2 I)$, the weighted overall mean,
whose law depends on $\mu$ only and which is independent of $\hat\delta$, and the
within-class scatter, whose law depends on neither. Under $\pi$ the posterior of $\delta$
therefore depends on the data only through $\hat\delta$; it is proportional to
$\exp(\hat\delta^\top\delta/\sigma^2)$ on the sphere, a von Mises--Fisher distribution
\citep{mardia2000directional} with mean direction $u = \hat\delta/|\hat\delta|$ and
concentration $\kappa = D|\hat\delta|/\sigma^2$ ($= nD|\hat\delta|/4$ when balanced). It is
invariant under rotations that fix $u$, so its second moment is
$M = \mathbb{E}[\delta\delta^\top \mid \hat\delta] = a\,uu^\top + b\,(I - uu^\top)$ with
$a = \mathbb{E}[(\delta^\top u)^2 \mid \hat\delta]$ and $b = (D^2 - a)/(d - 1)$. Also
$a \ge D^2/d \ge b$. The density of $t = \delta^\top u/D$ is proportional to
$e^{\kappa t}(1 - t^2)^{(d-3)/2}$; symmetrising in $t$ multiplies the symmetric density at
$\kappa = 0$ by $\cosh(\kappa t)$, which increases in $|t|$. Tilting a distribution by an
increasing function of $|t|$ raises the mean of every other increasing function of $|t|$
(Chebyshev's association inequality), so $\mathbb{E}[t^2]$ is at least its value $1/d$ at
$\kappa = 0$.

\emph{Step 4: the best subspace.} By Lemma~\ref{lem:subspace} an eraser of rank $d - k$
leaves $R = 1 - |P_S\delta|^2/D^2$ for a subspace $S$ of dimension $k$ (removing more only
lowers $R$, so take $\dim S = k$). Given $\hat\delta$, the expected captured separation is
$\mathrm{tr}(P_S M)$, which by Ky Fan's maximum principle \citep{fan1949theorem} is at most
the sum of the $k$ largest eigenvalues of $M$, that is $a + (k - 1)b$ because $a \ge b$.
Hence $\mathbb{E}[R \mid \hat\delta] \ge (1 - a/D^2)(d - k)/(d - 1)$.

\emph{Step 5: averaging.} Taking expectations,
$\mathbb{E}[R] \ge (1 - \mathbb{E}[a]/D^2)(d - k)/(d - 1)$. The factor
$1 - \mathbb{E}[a]/D^2$ is the Bayes risk of the best rank-one eraser (Step 4 with $k = 1$,
attained by $S = \mathrm{span}(u)$), which is
$\mathbb{E}[\sin^2\angle(\delta, \hat\delta)] = r_1(n)$, because the risk of removing $u$ is
the same for every $\delta$.

\emph{Tightness.} With $\Sigma$ known, whiten and remove $u$ together with $k - 1$
directions drawn uniformly from its orthogonal complement. Given $\hat\delta$, the random
directions capture on average a fraction $(k - 1)/(d - 1)$ of $|P_{u^\perp}\delta|^2$,
whose posterior mean is $(d - 1)b$, so the conditional capture is $a + (k - 1)b$ and the
Bayes risk equals the bound. The construction is equivariant under the orthogonal group,
so its risk is the same for every $\delta$ and equals the bound; the bound of part (1) is
therefore the minimax risk. For $k = 1$, by Lemma~\ref{lem:subspace} the residual of an
eraser depends only on $M = \Sigma^{1/2}\ker(A)^\perp$. An eraser with null space
$\mathrm{span}(\hat\delta)$ has $M^\perp = \mathrm{span}(\Sigma^{-1/2}\hat\delta)$, so it
leaves $\sin^2\angle(z, \Sigma^{-1/2}\hat\delta)$, whose expectation is $r_1(n)$ for every
$\delta$ and $\Sigma$, whatever else the eraser does.
\end{proof}

\begin{proof}[Proof of Corollary~\ref{cor:leak}]
After an edit with residual $R$ the two classes are Gaussian with Mahalanobis separation
$RD^2$, and the best linear probe has accuracy $L(R) = \Phi(c\sqrt R)$ with $c = D/2$. Its
derivative $c\,\varphi(c\sqrt R)/(2\sqrt R)$ decreases in $R$, so $L$ is concave on
$[0, 1]$ and lies above its chord: $L(R) \ge \tfrac12 + (\Phi(c) - \tfrac12)R$. Taking
expectations and applying Theorem~\ref{thm:bound} gives the result. Concavity also shows
that Jensen's inequality runs the other way, $\mathbb{E}[L(R)] \le L(\mathbb{E}[R])$, so a
lower bound on $\mathbb{E}[R]$ does not by itself bound expected leakage from below.
\end{proof}

\begin{proposition}\label{prop:closed}
With $\sigma^2 = 1/n_1 + 1/n_0$, $Q \sim \sigma^2\chi^2_{d-1}$, $Z \sim \mathcal{N}(0, 1)$
independent and $W = (D + \sigma Z)^2$,
$r_1(n) = \mathbb{E}[Q/(Q + W)]
= 1 - \mathbb{E}_Z\!\int_0^\infty W e^{-tW}(1 + 2\sigma^2 t)^{-(d-1)/2}\,dt$.
\end{proposition}

\begin{proof}
Decompose the estimation error $\epsilon = \hat\delta - \delta$ in whitened coordinates into
its component $\sigma Z$ along $z$ and the rest, whose squared norm is $Q$. Then
$\sin^2\angle(z, z + \epsilon) = Q/(Q + W)$. For the integral form, write
$W/(Q + W) = \int_0^\infty W e^{-t(Q + W)}\,dt$ and use
$\mathbb{E}\,e^{-tQ} = (1 + 2\sigma^2 t)^{-(d-1)/2}$.
\end{proof}

\paragraph{Closed-form approximation.} With $\mathbb{E}Q = (d - 1)\sigma^2$ and
$\mathbb{E}W = D^2 + \sigma^2$, the ratio of expectations is
$(d - 1)\sigma^2/(D^2 + d\sigma^2) = \frac{d - 1}{d}\,\frac{1}{1 + \tau}$ with
$\tau = D^2/(d\sigma^2)$ ($= nD^2/4d$ when balanced). A second-order expansion of
$Q/(Q + W)$ about the means, with $\mathrm{Var}\,Q = 2(d - 1)\sigma^4$ and
$\mathrm{Var}\,W = 4D^2\sigma^2 + 2\sigma^4$, adds
$2(d - 1)\sigma^4D^2/(D^2 + d\sigma^2)^3 = 2(d - 1)\tau/(d^2(1 + \tau)^3)$, which is
Eq.~\eqref{eq:lawclosed}. The correction is positive and at most $0.30/d$ (at
$\tau = 1/2$), so the ratio of expectations alone always underestimates $r_1$. We checked
the closed form against the integral, computed by Gauss--Hermite quadrature in $Z$ and
adaptive quadrature in $t$ and confirmed by Monte Carlo, on the grid
$d \in \{10, 60, 200, 512, 896\}$, $D^2 \in \{1, 5, 20, 35, 200\}$ and
$n \in \{6, 20, 50, 250, 1000, 5000\}$. The largest error of Eq.~\eqref{eq:lawclosed} is
0.0019 at $d = 10$, $6\times10^{-5}$ at $d = 60$ and below $10^{-5}$ for $d \ge 200$; the
simpler $1/(1 + nD^2/4d)$, which drops the factor $(d - 1)/d$, errs by at most 0.0049 at
$d = 200$ and 0.0019 at $d = 512$.

\paragraph{Scope.} Lemma~\ref{lem:subspace} and Steps 1 and 2 do not use Gaussianity;
Step 3 does. Part (1) covers every label-only procedure, including INLP with a regularised
probe and LEACE with any shrinkage; part (2) adds the stronger per-direction statement for
equivariant ones. The theorem bounds the expected residual separation, not leakage;
leakage is a monotone function of $R$ for Gaussian classes and close to one in our data
(Appendix~\ref{app:capture}).

\section{LEACE variants leave the same residual}\label{app:shrink}

For a binary attribute, LEACE's eraser has the estimated mean difference as its null space
whatever covariance estimate it uses, so by the tightness argument above all variants leave
the same residual separation. We check this on Pythia with Bias in Bios and on the
synthetic corpus (five repetitions, $n$ from 10 to 1000): LEACE with shrinkage $10^{-2}$
(our default), $10^{-1}$ and $0.5$, LEACE with Ledoit--Wolf shrinkage, mean-difference
projection in raw coordinates, and the oracle that whitens with the pool's within-class
covariance agree to three decimals at every $n$ (for example 0.526 at $n = 50$ on Bias in
Bios and 0.139 on synthetic). Shrinkage of $10^{-4}$ is the exception: at $n < d$ the
eigenvalue cut-off in our implementation then removes the null space of the sample
covariance, so the eraser has rank close to $n$ rather than $d - 1$ and leaves much less
(0.106 at $n = 50$), still above the bound for that rank. Leakage, unlike $R$, can differ
slightly between variants, because the logistic probe is not invariant to invertible
maps of the edited data.

\section{Simulations}\label{app:sims}

\paragraph{Isotropic case.} With $d = 200$, $D^2 = 20$ and 300 trials per cell, the
construction of Theorem~\ref{thm:bound} matches the bound within 0.004 at
$n \in \{20, 100, 500\}$ and $k \in \{20, 100, 180\}$, and $r_1(n)$ matches
the exact law, Eq.~\eqref{eq:law}, within Monte Carlo error (0.663 against 0.665 at
$n = 20$; the simpler $1/(1 + nD^2/4d)$ gives 0.667).

\paragraph{Unknown, anisotropic covariance.} With $d = 60$, $D^2 = 12$, a random
covariance with eigenvalues spread over five orders of magnitude, and 400 trials per cell,
we whiten in three ways before removing the estimated direction and $k - 1$ random
orthogonal ones: with the true covariance, with the within-class covariance of the
labelled sample (an affine-equivariant procedure), and with the covariance of 2000
unlabelled points (Table~\ref{tab:sim}). The first two match the bound within 0.002. The
third beats it at $n = 120$ and matches it at $n = 400$, as Section~\ref{sec:bound}
predicts.

\begin{table}[h]
\caption{Residual separation in simulation ($d = 60$, $D^2 = 12$), against the bound
$r_1(n)(d - k)/(d - 1)$}
\label{tab:sim}
\centering
\footnotesize
\begin{tabular}{llccc}
\toprule
$n$ & Whitening & $k = 15$ & $k = 30$ & $k = 45$ \\
\midrule
120 & bound & 0.107 & 0.071 & 0.036 \\
    & true covariance & 0.108 & 0.072 & 0.035 \\
    & labelled sample & 0.107 & 0.073 & 0.036 \\
    & 2000 unlabelled & 0.096 & 0.058 & 0.028 \\
\midrule
400 & bound & 0.035 & 0.024 & 0.012 \\
    & true covariance & 0.036 & 0.024 & 0.012 \\
    & labelled sample & 0.035 & 0.023 & 0.012 \\
    & 2000 unlabelled & 0.035 & 0.023 & 0.011 \\
\bottomrule
\end{tabular}
\end{table}

\section{Residual separation and leakage}\label{app:capture}

\begin{figure}[h]
\centering
\includegraphics[width=\linewidth]{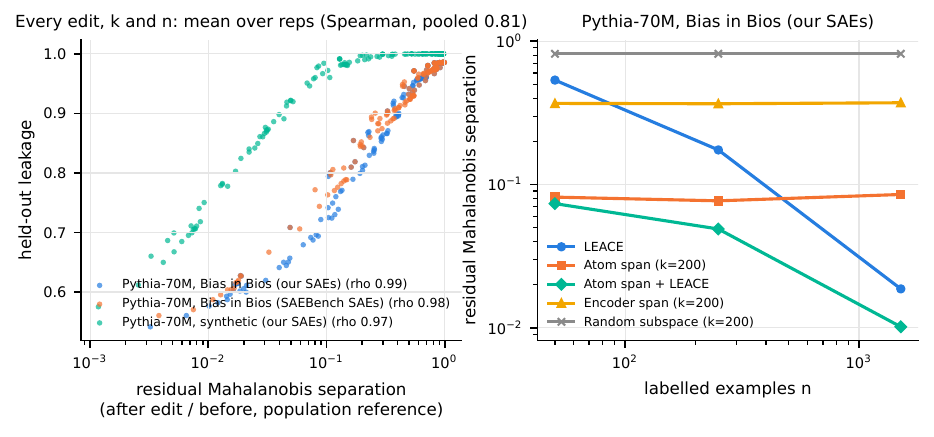}
\caption{Left: held-out leakage against residual separation for every edit, $k$ and $n$.
Right: residual separation against $n$ for rank-200 edits and LEACE on Pythia with Bias in
Bios}
\label{fig:capture}
\end{figure}

Figure~\ref{fig:capture} plots held-out leakage against $R$ for every edit, $k$ and $n$ on
the three Pythia settings, and $R$ against $n$ for rank-200 edits and LEACE. The Spearman
correlation between leakage and $R$ is 0.99 with our dictionaries, 0.98 with the SAEBench
dictionaries and 0.97 on the synthetic corpus. The atom span at $k = 200$ contains 99.4\%
of the class-mean difference already at $n = 50$; LEACE leaves 54\% of the separation at
$n = 50$ and reaches 2\% only at $n = 1508$.

\section{Additional results}\label{app:more}

\begin{figure}[h]
\centering
\includegraphics[width=\linewidth]{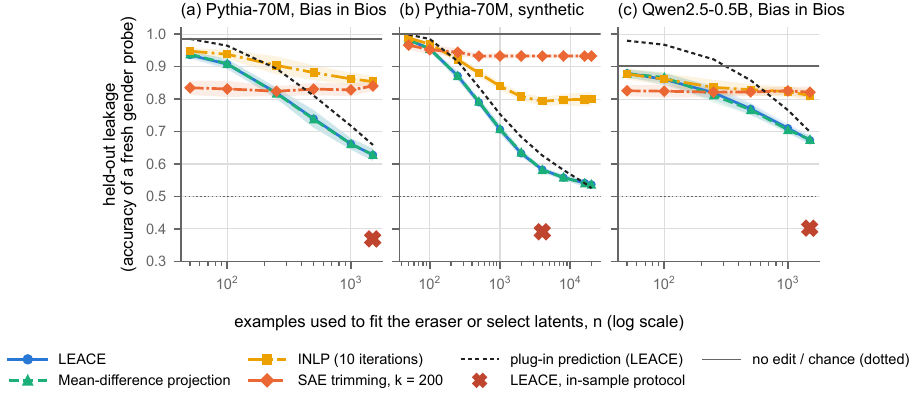}
\caption{Held-out leakage against the number of examples used to fit the edit (mean over
ten repetitions, band: one standard deviation). Red cross: LEACE under the in-sample
protocol. Dotted black: plug-in prediction. Horizontal lines: unedited leakage (solid) and
chance (dotted)}
\label{fig:curve}
\end{figure}

\begin{figure}[h]
\centering
\includegraphics[width=\linewidth]{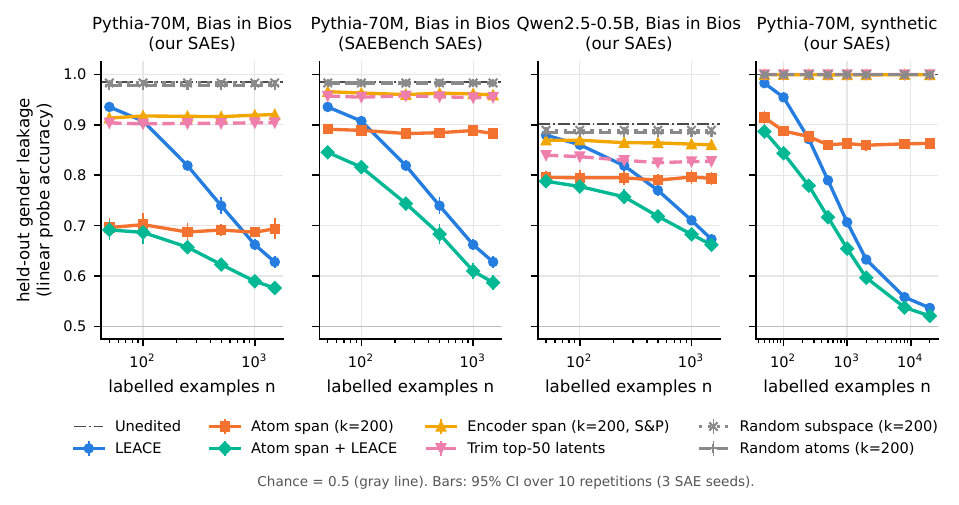}
\caption{Held-out leakage against $n$ for LEACE, the atom span ($k = 200$), the hybrid, the
encoder span, trimming and two random controls of the same rank. Means with 95\%
confidence intervals over ten repetitions}
\label{fig:atomspan}
\end{figure}

\paragraph{Leakage against $n$.}\label{app:curve} Figure~\ref{fig:curve} shows held-out
leakage against $n$ for the linear erasers and SAE trimming on the three original
settings, with the plug-in prediction $\hat L(n) = \Phi(\tfrac12\sqrt{R(\hat A)D^2})$
computed from pool statistics. Figure~\ref{fig:atomspan} shows the atom span, the hybrid
and the controls against $n$.

\begin{figure}[h]
\centering
\includegraphics[width=\linewidth]{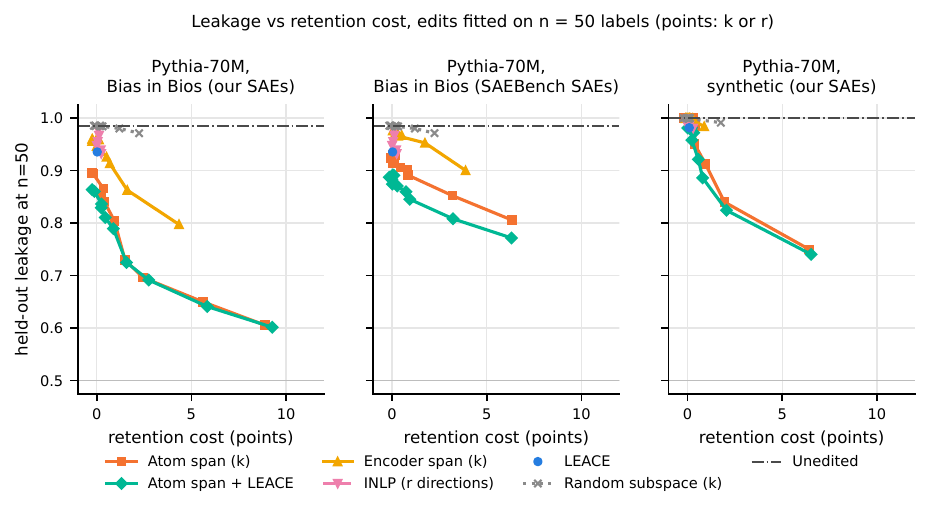}
\caption{Held-out leakage against retention cost for edits fitted on $n = 50$ labels}
\label{fig:pareto}
\end{figure}

\paragraph{Equal retention cost.} Figure~\ref{fig:pareto} plots leakage against the drop in
retention, sweeping $k$ for span edits and the number of directions for INLP, at $n = 50$.
Within one point of cost the atom span reaches 0.804 on Pythia with Bias in Bios and the
hybrid 0.789, against 0.936 for LEACE and 0.932 for the best INLP.

\begin{figure}[h]
\centering
\includegraphics[width=\linewidth]{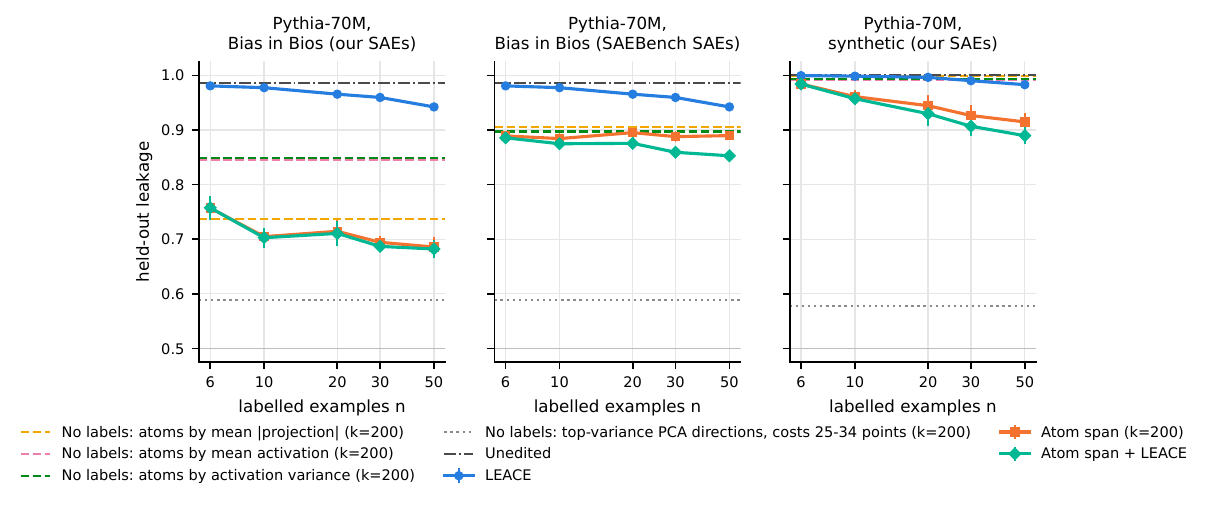}
\caption{Leakage of the atom span, the hybrid and LEACE fitted on 6 to 50 labels, with
label-free baselines. $k = 200$. Means with 95\% confidence intervals}
\label{fig:lowlabel}
\end{figure}

\paragraph{Few labels and no labels.}\label{app:lowlabel} Figure~\ref{fig:lowlabel} shows
the atom span, the hybrid and LEACE fitted on 6 to 50 labels, with label-free rankings.
On Pythia with Bias in Bios, six labels give 0.757 and ten give 0.705; removing the 200
highest-variance principal directions without labels brings leakage to 0.588 but costs 33.6
points of retention.

\paragraph{Debiasing outcome.}\label{app:ood} Table~\ref{tab:ood} gives balanced-set
accuracy of task classifiers trained with $s$ perfectly predictive of $y$, after each edit
fitted on $n$ pool examples.

\begin{table}[h]
\caption{Balanced-set task accuracy after training with $s = y$ on every training example,
by edit and number of fitting examples. Five repetitions}
\label{tab:ood}
\centering
\footnotesize
\setlength{\tabcolsep}{3pt}
\fitwidth{%
\begin{tabular}{lccccc}
\toprule
Edit, $n$ & Pythia BiB & Qwen BiB & Pythia CC & Qwen CC & Pythia synth \\
\midrule
None & 0.647 & 0.909 & 0.561 & 0.556 & 0.044 \\
LEACE, 250 & 0.903 & 0.931 & 0.596 & 0.585 & 0.614 \\
LEACE, 1000 & 0.922 & 0.949 & 0.633 & 0.614 & 0.700 \\
LEACE, all & 0.926 & 0.953 & 0.669 & 0.651 & 0.748 \\
INLP, all & 0.906 & 0.937 & 0.669 & 0.612 & 0.597 \\
Trimming 200, all & 0.900 & 0.917 & 0.601 & 0.589 & 0.521 \\
\bottomrule
\end{tabular}}
\end{table}

\begin{figure}[h]
\centering
\includegraphics[width=\linewidth]{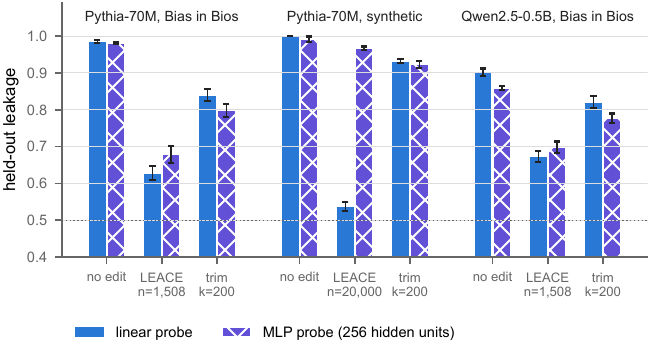}
\caption{Leakage measured with a linear and an MLP probe before editing, after LEACE at the
largest $n$, and after trimming 200 latents (three repetitions)}
\label{fig:mlp}
\end{figure}

\paragraph{Nonlinear probes.}\label{app:mlp} An MLP probe with one hidden layer of 256 units
reads slightly more than the linear probe after LEACE in our main real-text settings (0.679
against 0.628 on Pythia with Bias in Bios, 0.556 against 0.554 on Pythia with CivilComments,
at the largest $n$). That does not carry over to the larger pools of
Section~\ref{sec:large} (Table~\ref{tab:mlplarge}). After LEACE with 4000 labels the MLP
reads gender at 0.77 to 0.83, against 0.58 to 0.65 for the linear probe, and profession at
0.88 to 0.93, against 0.58 to 0.67. For profession the MLP loses at most 0.05 to an edit that
takes the linear probe most of the way to chance. The pools differ in occupations, size and
number of probe-training examples, and we did not separate these causes. On the synthetic
corpus the gap is also large: after LEACE fitted on 20{,}000 examples
the linear probe reads 0.537 and the MLP 0.967 (Figure~\ref{fig:mlp}). A linear probe at
chance says nothing about nonlinear readability \citep{ravfogel2022kernel}.

\begin{table}[h]
\caption{Leakage of a linear probe and of an MLP probe in the larger pools, before editing
and after LEACE fitted on $n$ labels. Means over three occupation pairs and three
repetitions}
\label{tab:mlplarge}
\centering
\footnotesize
\setlength{\tabcolsep}{5pt}
\fitwidth{%
\begin{tabular}{llcccccc}
\toprule
 & & \multicolumn{2}{c}{Unedited} & \multicolumn{2}{c}{$n = 1000$} & \multicolumn{2}{c}{$n = 4000$} \\
Model & Attribute & linear & MLP & linear & MLP & linear & MLP \\
\midrule
Pythia-70M & gender & 0.989 & 0.987 & 0.698 & 0.817 & 0.582 & 0.783 \\
Pythia-70M & profession & 0.917 & 0.932 & 0.689 & 0.885 & 0.578 & 0.883 \\
Qwen2.5-0.5B & gender & 0.923 & 0.919 & 0.719 & 0.809 & 0.600 & 0.772 \\
Qwen2.5-0.5B & profession & 0.937 & 0.945 & 0.732 & 0.925 & 0.601 & 0.924 \\
Gemma-2-2B & gender & 0.988 & 0.984 & 0.811 & 0.890 & 0.651 & 0.832 \\
Gemma-2-2B & profession & 0.951 & 0.953 & 0.810 & 0.933 & 0.666 & 0.932 \\
\bottomrule
\end{tabular}}
\end{table}

\begin{figure}[h]
\centering
\includegraphics[width=\linewidth]{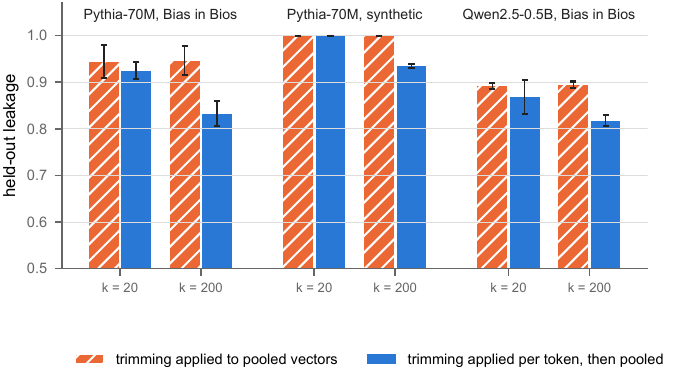}
\caption{Held-out leakage after trimming $k$ latents, with the SAE applied to pooled vectors
(hatched) or per token (solid)}
\label{fig:pooling}
\end{figure}

\paragraph{SAE trimming.} Deleting latents ($x - \sum_{i \in S} z_i(x)\,d_i$) must be
applied per token, the input the SAE was trained on. Because
$\frac1T\sum_t (x_t - \sum_{i\in S} z_i(x_t)d_i) = \bar x - \sum_{i\in S}\bar z_i d_i$,
storing each text's mean latent activations gives exact per-token trimming for any set
$S$. Applied to pooled vectors instead, trimming 200 latents leaves 0.947 against 0.833 per
token on Pythia with Bias in Bios (Figure~\ref{fig:pooling}). Trimming's leakage does not
change with $n$ (0.82 to 0.84 at $k = 200$ from $n = 50$ to 1508), because its edit is set
by the dictionary.

\section{Experimental details}\label{app:details}

\begin{table*}[t]
\caption{Settings}
\label{tab:settings}
\centering
\footnotesize
\begin{tabular}{p{0.19\linewidth}p{0.35\linewidth}p{0.35\linewidth}}
\toprule
 & Pythia-70M-deduped & Qwen2.5-0.5B \\
\midrule
Layer, width & block 3 of 6, $d = 512$ & block 15 of 24, $d = 896$ \\
Own SAEs & TopK, 40 active, width 4096, 3 seeds & TopK, 40 active, width 8192, 3 seeds \\
SAE training & token activations, 8 epochs, lr $10^{-3}$ & token activations, 8 epochs, lr $10^{-3}$ \\
SAE audit (BiB) & explained variance 0.983, 9--10\% dead & explained variance 0.998, 65--66\% dead \\
Public SAEs & SAEBench TopK, $k = 40$, widths 4096 (two) and 16{,}384 & none \\
Erasure pools & 3008 (BiB), 4840 (CC), 24{,}000 (synth) & 3008 (BiB), 4840 (CC) \\
Probe sets & 750 + 750; 2000 + 2000 (synth) & 750 + 750 \\
Repetitions & 10 (leakage), 5 (debiasing), 3 (MLP, model cost, exp.~33) & same \\
Model-cost texts & 160 (BiB), 300 (CC) & 300 \\
Hardware & laptop CPU; one T4 for CC & one NVIDIA T4 \\
\bottomrule
\end{tabular}
\end{table*}

The Bias in Bios dictionaries were trained on unlabelled biographies from the same source
as the erasure pool, and 1817 of the 3008 pool biographies are among their training text.
Restricting the fitting and probe sets to the 1191 unseen biographies, the atom span leaves
0.752 against 0.933 for LEACE at $n = 50$, so having seen the text does not explain the
gain. Code, configurations and every results file are released with the paper; the numbers in the text are produced by \texttt{experiments/paper\_numbers.py} and
\texttt{experiments/exp37\_paper\_numbers.py}.

\paragraph{Larger pools (Section~\ref{sec:large}).} From the full Bias in Bios data we take
professor and physician, journalist and psychologist, and attorney and teacher biographies,
6000 per combination of occupation and gender, which gives 24{,}000 per pair. Each
pool is used twice, with gender as the attribute and profession as the task, and the other
way round. Probe-training and probe-test sets have 2000 examples each, and the fitting set
is drawn from the rest, class-balanced, with $n \in \{10, 50, 250, 1000, 4000\}$. There are
five repetitions, three for the MLP and for model cost. The layers are block 3 of
Pythia-70M ($d = 512$), block 15 of Qwen2.5-0.5B ($d = 896$) and block 12 of Gemma-2-2B
($d = 2304$), counted from 0. The dictionaries are a SAEBench TopK SAE of width 4096 for
Pythia and the Gemma Scope residual-stream SAE of width 16{,}384 with average $L_0$ of 82 for
Gemma; on our pools they explain 0.97 to 0.98 and 0.81 to 0.83 of the variance. Beginning-of-sequence tokens are
excluded from pooling and from the edits. The next-token loss is measured on 300 further
professor and physician biographies.

\section{Relation to earlier versions}\label{app:earlier}
The first version of this preprint (v1) presented the sparse-autoencoder atom span as the
main result and compared it with other bases fitted on less unlabelled data than the SAE.
The second version (v2) added the label-count law, the lower bound for prior-free erasers, a second
real benchmark (CivilComments), bases fitted on the SAE's own unlabelled data, and the
cost of each edit inside the model. With matched unlabelled data the SAE is not uniquely
effective, and the v1 claim that other bases do worse holds on Bias in Bios only. An
earlier version of the work, submitted to AISTATS 2027 and withdrawn, fitted every eraser
on the probe's own pool and applied token-trained dictionaries to pooled vectors; both
choices are corrected here.

This version (v3) corrects v2 in five places. (i) Theorem~\ref{thm:bound} now covers every
label-only procedure in the worst case, and it states that the bound is attained for $k > 1$
when the covariance is known; v2 did not state that condition. (ii) v2 called LEACE's
shrinkage a weak prior; for a binary attribute it has no effect on the residual
(Appendix~\ref{app:shrink}). (iii) v2 reported 318 points for the law. Seven were
duplicates, and only 35 of the other 311 are pure predictions, which we now report
separately. (iv) v2 concluded from Bias in Bios and CivilComments that a dictionary escapes
the bound; the new pools show that this depends on the attribute. (v) v2 found that an MLP
reads about as much as a linear probe after LEACE on real text; that fails in the larger
pools (Table~\ref{tab:mlplarge}). The variance-matched control and the Gemma-2-2B results
are new.

\end{document}